\documentclass[10pt,letterpaper]{article}
\usepackage[letterpaper,left=1in,right=1in,top=.9in,bottom=.93in]{geometry}
\usepackage[T1]{fontenc}
\usepackage{lmodern,amsmath,amssymb,booktabs,graphicx,microtype}
\usepackage[font=small,labelfont=bf,skip=6pt,hypcap=false]{caption}
\usepackage[hidelinks]{hyperref}
\hypersetup{pdftitle={ReCast — Compressing Recurrent Checkpoints with Three Inputs},pdfauthor={Kezhuo Yang, Xiaobing Ma, Guangyou Wang, Junqi Yang}}
\newcommand{\para}[1]{\par\smallskip\textbf{#1.}\enspace}
\newcommand{\TV}{\mathrm{TV}}
\newcommand{\KL}{\mathrm{KL}}
\newcommand{\E}{\mathbb E}

\renewcommand{\arraystretch}{1.16}
\makeatletter\let\rows\@@input\makeatother

\begin{document}
\begin{center}
{\fontsize{19}{21}\selectfont\bfseries ReCast}\\[3pt]
{\fontsize{15.6}{18}\selectfont\bfseries Compressing Recurrent Checkpoints with Three Inputs}\\[7pt]
{\large Kezhuo Yang\textsuperscript{1}\quad Xiaobing Ma\textsuperscript{2}\quad Guangyou Wang\textsuperscript{1}\quad Junqi Yang\textsuperscript{1}}\\[5pt]
{\small \textsuperscript{1}Shanghai Jiao Tong University\qquad \textsuperscript{2}South China University of Technology}
\end{center}
\begin{abstract}
Hybrid language models must recover a recurrent matrix at each cached branch point. We introduce ReCast, a checkpoint codec that predicts this matrix from the three inputs already stored for the layer's short convolution. Learned measurements correct the forecast, with adaptive per-head scales and sparse protection for outliers. On 320 held-out requests with Qwen3.5-2B, ReCast-3 uses 40\% less recurrent storage than a two-axis four-bit quantizer (1.50 vs.\ 2.50\,MiB) and lowers mean total variation by 29.6\%. It keeps measured next-token accuracy within 0.12 percentage points of the baseline and improves agreement with the original model's top token by 1.02 points. For large checkpoint pools, ReCast-KV further reduces mean total variation by replaying a longer history inferred from attention keys and values. In a capacity-constrained scoring queue at 2.5\,GiB, ReCast-3 increases throughput by 5.4\% and reduces p95 latency from 388 to 362\,ms.
\end{abstract}

\section{Introduction}
Suppose two continuations share a prompt. An attention layer can serve both by indexing the same keys and values. A recurrent layer overwrites its state at each token. Returning to the branch point requires saving a checkpoint or replaying part of the prefix~\cite{sparse,tail,pc}. In Qwen3.5-2B~\cite{qwen}, the FP32 recurrent matrices at one branch occupy 18\,MiB. A thousand such branches take almost 18\,GiB before counting attention.

ReCast uses the same three layer inputs twice. They restore the convolution buffer and, through the model's own update rule, predict the latest writes to the matrix. Our default reader, \textbf{ReCast-3}, combines this forecast with measurements of the saved state. An optional reader, \textbf{ReCast-KV}, estimates older inputs from the attention cache. Its predictor is shared across checkpoints, so more branch points make a longer forecast affordable.

\begin{center}
\includegraphics[width=.99\linewidth]{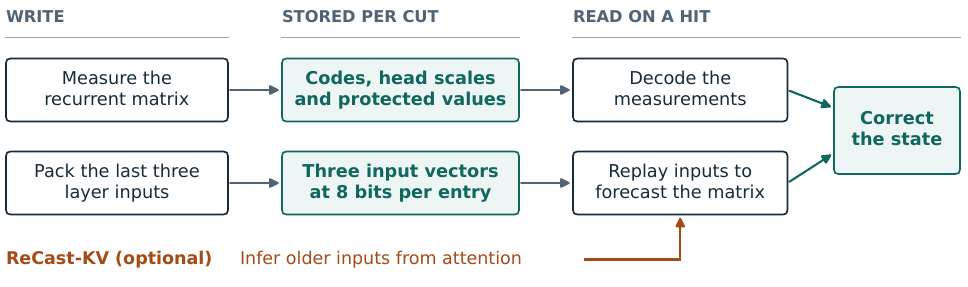}
\captionof{figure}{\textbf{ReCast-3 replays three inputs on a cache hit.} The writer measures the matrix directly. ReCast-KV extends the replay with older inputs estimated from attention. Each reader uses a measurement plan fitted to its forecast.}
\end{center}

At equal storage and with the same protection, adding the three-input forecast to direct transform coding lowers mean total variation by 6.3\%. The storage gain depends on how branches share attention pages. In a PRM800K reasoning tree with a checkpoint at every step boundary, the sparse-only variant of ReCast-3 saves over 40\% of the entire persistent cache relative to a two-axis four-bit quantizer.

\clearpage\section{Recurrent State at a Cached Prefix}
\subsection{Independent Recovery}
A \emph{cut} is a token position at which the cache may resume computation. The writer sees the exact state after prefilling the prefix. The reader has the saved checkpoint, the corresponding attention cache, prefix token IDs, the frozen language model and a fixed decoder. The reader can resume from any cut independently, without future tokens or neighboring checkpoints.

In a gated delta network~\cite{gdn}, a head with matrix $S_t$, unit key $k_t$, value $v_t$, decay $\gamma_t$ and write gate $\beta_t$ applies
\begin{equation}
 S_t=\gamma_t S_{t-1}+
 \beta_t k_t\left(v_t-\gamma_t S_{t-1}^{\top}k_t\right)^\top .
 \label{eq:update}
\end{equation}
The current query reads the updated matrix. To see what three inputs can recover, let $M_t=\gamma_t(I-\beta_t k_t k_t^\top)$ and $W_t=\beta_t k_t v_t^\top$. Unrolling Eq.~\eqref{eq:update} gives
\[
 S_t=\underbrace{M_t M_{t-1} M_{t-2}S_{t-3}}_{\text{older state}}
 +\underbrace{M_t M_{t-1}W_{t-2}+M_t W_{t-1}+W_t}_{\text{three recent writes}} .
\]
With exact gates, keys and values, replay from zero recovers the recent writes. In practice the short convolution also depends on inputs to the left of the replay window. ReCast-3 therefore approximates the second term. The measurements must correct both the missing older state and the replay error.

\para{The storage contract}
We distinguish $N$, the number of checkpoints sharing a trained reader, from the number of evaluation requests. For $F$ bytes of shared tensors and a fixed packet of $p$ bytes, the recurrent charge per cut is
\begin{equation}
 B_{\mathrm{cut}}=p+F/N . \label{eq:cost}
\end{equation}
The packet includes the input history, packed scalar codes, head scales and protected values with their positions. We charge every trained matrix and index table in $F$. We keep the attention representation fixed within a comparison. Section~\ref{sec:serving} adds the cost of the attention cache and token IDs. Model weights, allocator slack and temporary work buffers are outside this measure of persistent storage.

\para{A concrete budget}
With $N=1{,}024$ and a 1.50\,MiB budget, ReCast-3 uses 75,264,820 shared bytes and a 1,499,362-byte packet. ReCast-KV has 115,003,988 shared bytes and a 1,460,554-byte packet. Thus it must recover enough information from attention to offset 38,808 fewer bytes of measurements per cut. The shared charge captures this trade-off.

\subsection{Relation to Other Cache Designs}
\para{State retention}
Sparse caching selects branch positions~\cite{sparse}. Replay methods trade retained state for more local computation~\cite{tail,sr}, while decay can guide retention by head~\cite{dasc}. PrefixChain and WEAVE exploit changes between related checkpoints~\cite{pc,weave}. We share PrefixChain's observation that a short input history can restore a convolution. We ask how far the same inputs can go toward recovering a single surviving matrix. This leaves the admission and eviction policy free to discard nearby cuts.

\para{Quantization targets}
Prior work distinguishes active and resting states~\cite{tier}, exploits low rank~\cite{sink}, and optimizes quantization across layers or memory types~\cite{step,joint,auto}. LeapQuant and LoReS address outliers and repeated rounding in active states~\cite{leap,lores}. KVQuant stores sparse exceptions in the attention cache~\cite{kvq}. Our exceptions are readings of a learned transform of a resting recurrent state. They compete for space with ordinary measurements.

\para{Information available at recovery}
Transform coding can compress attention itself~\cite{kvtc,dckv}. Cache translation and replay use dependencies across models~\cite{translate,cross}. Here we use two memories of one model at the same prefix~\cite{swap}. As in source coding with decoder side information~\cite{wz}, a predictor available at recovery changes which measurements are useful. We fit a finite set of scalar corrections and measure their effect on the model's output distribution.

\clearpage\section{ReCast Checkpoint Encoding and Recovery}
\label{sec:codec}
ReCast pairs a forecast of the recurrent matrix $S$ with measurements of $S$ itself. Adaptive scales capture variation across heads, and a small set of explicit readings preserves outliers. We describe the 2B configuration below. Both readers use the same encoding procedure with a measurement plan fitted to their forecast.

\subsection{Two Uses of the Same Three Inputs}
For each of 18 recurrent layers we save three normalized inputs of dimension 2,048. A group of 64 entries uses signed eight-bit integers with a two-byte scale. The full history costs $18\cdot3\cdot2{,}048\cdot66/64=114{,}048$ bytes per cut. All readers, including the spatial baseline, use these inputs to restore the convolution.

\textbf{ReCast-3} starts with a zero matrix, pads the convolution on the left with zeros, and replays the inputs through the model's own projections and gated updates. Call the resulting forecast $P$. It requires no full attention or feed-forward pass. \textbf{ReCast-KV} uses attention features to estimate earlier inputs and runs 64 updates ending with the same three stored inputs (Section~\ref{sec:learn}). Both readers correct systematic errors with a mean fitted on training examples.

\subsection{Adaptive Per-Head Scaling and Sparse Outlier Protection}
Let $m=\E S$ and $T(X)=AXV$ for an invertible $A$ and orthogonal $V$ fitted per head. The measurement plan assigns width $b_j\in\{0,1,2,4,8\}$ to each transformed coordinate. For every retained coordinate $j$ in head $h$, compute
\[
 z_j=[T(S-m)]_j,\qquad s_j=\sqrt{\E z_j^2},\qquad u_j=z_j/s_j .
\]
Here $s_j$ is fixed during training. Two effects can push $u_j$ outside a low-bit grid. An entire head may have atypical amplitude on this prefix, or a few readings may be extreme even for that head. A scale large enough to fit a single extreme value wastes resolution on its neighbors. On eight high-error RepoBench-P requests, substituting 2,048 true readings reduces mean KL from .462 to .011, whereas substituting the true convolution buffer gives .464 (Appendix~\ref{app:controls}).

\para{One reserve for both effects}
On the set $I_h$ of transmitted coordinates in head $h$, compute the root mean square $r_h$ of $u_j$. Select the 1,952 largest $|u_j|/r_h$ across all heads. Recompute $r_h$ excluding these entries, with a floor of .001 in both passes. The writer quantizes $u_j/r_h$ at the assigned width for every retained coordinate. It also stores each selected position and its original $z_j$. This uses exactly
\[
 \underbrace{288\cdot 2}_{\text{BF16 head scales}}+
 \underbrace{1{,}952\cdot(4+2)}_{\text{position and BF16 reading}}=12{,}288\ \text{bytes}.
\]
We subtract this reserve before allocating the bitstream. The fixed layout keeps the ordinary codes for protected entries and requires no search at read time.

\subsection{Correcting the Forecast at Recovery}
Multiply each decoded scalar by $s_jr_h$ and overwrite protected entries with the saved readings to obtain $\hat z_j$. For $Y=P+\E(S-P)$ and $B=A^{-1}$, the restored matrix is
\begin{equation}
 \widetilde S=Y+BCV^\top,\qquad
 C_j=\begin{cases}
 \alpha_{jb_j}\big(\hat z_j-[T(Y-m)]_j\big)& b_j>0,\\
 0& b_j=0 .
 \end{cases}\label{eq:recovery}
\end{equation}
A perfect measurement with unit gain cancels the forecast on that coordinate. Omitted coordinates retain it. The writer measures $S$ directly and never needs to evaluate $P$.

\clearpage\section{Learning the Measurement Plan}
\label{sec:learn}
The backbone stays frozen. We fit the predictor, transform, gains and widths on training prefixes. At a fixed price a larger predictor leaves less room for measurements. Each choice of predictor therefore gets its own fitted code, including the control \textbf{Direct}, which sets $P=0$ and uses the three inputs only to restore the convolution.

\subsection{Fitting the ReCast-KV Forecast}
Qwen3.5-2B interleaves groups of three recurrent blocks with full attention. For each of the last 68 positions we undo rotary encoding on the cached keys and concatenate keys and values from the attention layers bracketing each group. At the left boundary we substitute the first 1,024 entries of the normalized token embedding for the missing attention observation.

Six affine maps predict the normalized inputs of all 18 recurrent layers. We fit each map by centered ridge regression on 192 training prefixes. The first layer can use the embedding directly. We replace the last three predictions in each layer with its stored inputs. Four positions prime the convolution, then we replay 64 recurrent steps from zero. The packed four-bit regression bank costs 40.62\,MiB in shared storage. ReCast-3 uses the model projections directly.

\subsection{Weighting Errors by Their Effect on the Model}
Let $E=S-Y$ be the forecast error. We estimate a positive semidefinite row metric $G$ from gradients of randomized logit probes through 16 continuation positions on 256 calibration prefixes. This metric approximates sensitivity of the next-token distribution to changes in the state. Appendix~\ref{app:fit} gives the estimator and regularization.

For $LL^\top$ equal to the regularized second moment $\E[EE^\top]$, diagonalize $L^\top G L=U\Lambda U^\top$. Set $A=U^\top L^{-1}$, $B=LU$ and take $V$ from the eigensystem of $\E[E^\top G E]$. Since $B^\top G B=\Lambda$, the weighted loss separates exactly in this basis,
\[
 \|G^{1/2}(E-BCV^\top)\|_F^2
   =\sum_{i,j}\lambda_i\big([AEV]_{ij}-C_{ij}\big)^2 .
\]
We use the damped metric to construct the basis and the diagonal weights $w_j$ of the undamped metric in that basis to score the flattened coordinates.

\para{Fitting the correction}
Write $e_j=[T(E)]_j$ and let $y_{jb}$ be the parenthesized difference in Eq.~\eqref{eq:recovery} on a fixed grid of width $b$. With $a=\E[e_jy_{jb}]$ and $v=\E[y_{jb}^2]$, the bounded least-squares gain and its reduction in calibration loss are
\[
 \alpha_{jb}=\operatorname{clip}_{[0,1.3]}(a/v),\qquad
 g_{jb}=w_j(2\alpha_{jb}a-\alpha_{jb}^2v).
\]
We fit these quantities using the calibration scale $s_j$. The per-request scale and protected readings change the dequantized values at deployment while keeping these gains fixed. The resulting score is a surrogate for the adaptive codec.

\para{Charging the metadata}
A retained coordinate costs $c_b=b+80/N$ bits per cut, including a shared 32-bit index, 16-bit gain and 32-bit scale. For a price $\eta$, choose the width maximizing $g_{jb}-\eta c_b$, allowing zero at zero cost. We bisect $\eta$ to fit the budget after fixed costs. 

\para{Choosing a reader}
At a given bit price, the ReCast-KV forecast has to reduce the remaining loss by more than the value of the measurements displaced by its regression bank. A group of heads can share that charge. Appendix~\ref{app:fit} derives the group rule. We use it to predict when the longer reader is worth considering and evaluate the two fixed readers separately, since mixing heads can require running both forecasts.

\clearpage\section{Fidelity--Storage Trade-offs and Component Ablation}
\label{sec:main}
We evaluate Qwen3.5-2B at a design capacity of 1,024 cuts. We fixed the adaptive policy before scoring 320 held-out requests, half code and half prose, with one cut per item. Appendix~\ref{app:data} identifies the prespecified contrasts and the sources of each evaluation set.

\para{Metrics}
For reference distribution $p$ and restored distribution $q$, we report total variation $\TV=\frac12\sum_v|p_v-q_v|$ and $\KL(p\Vert q)$ in nats. We average 16 teacher-forced predictions within a request, then average requests. Agreement measures how often the top token matches the uncompressed model's choice. Accuracy and negative log likelihood (NLL) use the observed token. Paired 95\% intervals resample requests within source 10,000 times. Code tail KL averages the worst 5\% of code requests for each reader, reselected in every resample.

\begin{center}
\captionof{table}{\textbf{Full codec on 320 held-out requests.} Direct and ReCast use both protections. Bold marks our default. MiB includes shared tensors at 1,024 cuts. TV and KL are multiplied by 1,000. Tail is KL in nats on the worst 8 of 160 code requests. Agreement and accuracy are percentages.}
\label{tab:main}
\small
\begin{tabular*}{.99\linewidth}{@{\extracolsep{\fill}}lrrrrrrr@{}}
\toprule
Reader & MiB & TV & KL & Tail & Agree & Acc. & NLL\\
\midrule
\rows mainrows.tex
\bottomrule
\end{tabular*}
\end{center}

\para{Storage and fidelity}
At 1.50\,MiB, ReCast-3 uses 40.0\% less storage than Dual 4, our two-axis four-bit quantizer adapted from STEPQuant~\cite{step}. It improves TV on 275 of 320 requests. Mean TV falls by 29.6\%, a difference of $-.00680$ $[-.00762,-.00596]$, and mean KL falls by 44.0\%. Agreement increases by 1.02 percentage points $[.55,1.50]$ with a measured accuracy change of $-.12$ points $[-.41,.16]$. The 1.00\,MiB configuration trades 6.9\% higher TV for 60\% less storage relative to Dual 4.

\para{Contribution of the forecast}
At 1.50\,MiB, ReCast-3 reduces TV by 6.3\% against Direct, a paired change of $-.00109$ $[-.00157,-.00066]$. Both use the same transform-learning procedure, bit budget and protection. ReCast-KV achieves the lowest mean TV, while ReCast-3 achieves the lowest mean KL and highest agreement.

\begin{center}
\captionof{table}{\textbf{Component ablation at 1.00\,MiB.} TV uses all 320 requests and tail KL uses code only. Times are median GPU milliseconds for ReCast-3 (Appendix~\ref{app:time}). Dashes indicate unmeasured times.}
\label{tab:ablation}
\small
\begin{tabular*}{.97\linewidth}{@{\extracolsep{\fill}}lrrrrrr@{}}
\toprule
&\multicolumn{2}{c}{ReCast-3}&\multicolumn{2}{c}{ReCast-KV}&\multicolumn{2}{c}{ReCast-3 time}\\
\cmidrule(lr){2-3}\cmidrule(lr){4-5}\cmidrule(lr){6-7}
Policy & TV $\times10^3$ & Tail & TV $\times10^3$ & Tail & Write & Read\\
\midrule
\rows ablationrows.tex
\bottomrule
\end{tabular*}
\end{center}

\para{Choosing a write policy}
Combining both protections gives each reader its lowest mean TV and code tail KL. For ReCast-3, mean TV improves by 7.1\% over scaling alone and writes take 5.65\,ms versus 7.22\,ms for 2.50\,MiB Dual 4. For latency-sensitive writes, sparse protection alone takes 0.94\,ms and cuts code tail KL by over 93\% relative to the fixed grid (.525 to .036).

\clearpage\section{Distribution and Generation Fidelity}
\label{sec:general}
\subsection{Generalization Across Workloads and Tail Characterization}
We compare the same 1.50\,MiB ReCast-3 reader with 2.50\,MiB Dual 4 across four sets. The held-out requests in Table~\ref{tab:main} measure performance on new inputs. Three retrospective sets cover five types of branches and continuations, an extension to three additional sources, and a balanced collection of code and bilingual prose. These sets informed the codec design.

\begin{center}
\includegraphics[width=.99\linewidth]{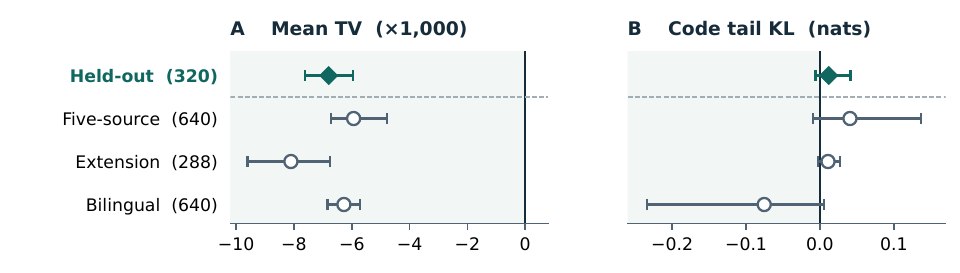}
\captionof{figure}{\textbf{ReCast-3 minus Dual 4 at 2B.} Negative values favor ReCast-3. The left panel compares mean TV across each set. The right compares mean KL on each reader's worst 5\% of code requests. Bars show paired 95\% bootstrap intervals. The dashed line separates held-out and retrospective results.}
\label{fig:effects}
\end{center}

ReCast-3 lowers mean TV by 29.5--32.6\% across the four sets and improves TV on 1,615 of the 1,888 distinct requests. Top-token agreement increases by .61--1.02 percentage points, with all four intervals above zero. The accuracy and NLL intervals include zero. ReCast-KV further reduces mean TV by 1.9--3.9\% relative to ReCast-3.

\para{Characterizing residual failure modes}
The spread in tail KL in Figure~\ref{fig:effects} motivates a closer look at code. We vary the format of a string while holding the preceding program fixed. In each of 48 LCC documents we keep the first 1,856 tokens and vary the next 192. Removing separators from hexadecimal text increases TV for each ReCast reader on 47 of 48 documents. For ReCast-KV the mean increase is .00710 $[.00593,.00833]$, with maximum TV of .035 on continuous hex. Random letters also raise error, pointing to sensitivity beyond punctuation (Appendix~\ref{app:code}).

\subsection{Reproducing Generated Code}
A change in a single greedy prediction can alter the rest of a line. To capture this effect, we let each reader generate up to 64 tokens on 256 separate LCC and RepoBench-P prompts, following its own predictions after the cut. We compare the first eligible line with the uncompressed model's output using the LongBench line filter~\cite{longbench}. We also count matches to the dataset reference. ReCast-3 matches 17 of 256 reference lines, the uncompressed model matches 18, and ReCast-KV and Dual 4 each match 16.

\para{Exact reproduction}
At 1.50\,MiB, ReCast-3 reproduces 218 of 256 lines and ReCast-KV reproduces 228, compared with 210 for Dual 4 at 2.50\,MiB. ReCast-KV gains 7.03 percentage points $[1.95,12.11]$ over Dual 4 and 3.91 points $[0,7.81]$ over ReCast-3. Using an uncompressed reference generated with a different batch size gives 227 matches for ReCast-KV and 211 for Dual 4, a gap of 6.25 points $[1.17,11.33]$. 

\clearpage\section{Scaling the Attention Forecast}
\label{sec:kv}
ReCast-KV spends some of the storage budget on a shared predictor to extend the three-input replay. As the number of cuts $N$ grows, each cut pays a smaller share of the predictor and can afford more measurements. We vary $N$ to locate the point at which the longer forecast improves fidelity.

\subsection{Pool Size and Attention Precision}
We evaluate the same 640 five-source requests and token IDs at three Qwen3.5 scales. To isolate the forecast, we use the fixed calibration grid for both readers and refit the bit allocation at every pool size. The storage cap grows in proportion to recurrent matrix entries. At 2B there are 288 heads. Both 4B and 9B have 768.

\begin{center}
\captionof{table}{\textbf{Fixed-grid forecasts across pool sizes.} Mean TV and paired differences are multiplied by 1,000. Change is relative to ReCast-3. Negative values favor ReCast-KV. Each row charges the input history, measurements, basis matrices and the reader's parameters.}
\label{tab:scale}
\small
\begin{tabular*}{.99\linewidth}{@{\extracolsep{\fill}}lrrrrrr@{}}
\toprule
Scale & KiB / cut & Cuts & ReCast-3 & ReCast-KV & Change & Difference (95\%)\\
\midrule
\rows pools.tex
\bottomrule
\end{tabular*}
\end{center}

\para{The crossover shifts with model size}
At 2B and 4B, ReCast-KV improves mean TV at both 512 and 1,024 cuts. At 9B the predictor costs 865\,KiB per cut at 256 cuts and 216\,KiB at 1,024. At 512 cuts, ReCast-KV has a 4.2\% advantage in calibration loss and 2.8\% higher measured TV than ReCast-3. At 1,024 cuts, ReCast-KV reduces measured TV by 4.8\%.

\para{Matching the attention precision}
On 480 requests with four-bit attention, refitting just the regression bank on quantized features reduces mean TV from .03227 to .02502, improving on .02660 for ReCast-3. The update preserves all previously written recurrent packets (Appendix~\ref{app:precision}).

\subsection{Transfer Across Model Sizes and Recurrences}
\para{Full protection at 9B}
On the 256 code requests in the 9B sweep, adding adaptive scales and sparse protection to fixed-grid ReCast-KV reduces mean TV by 34.0\% and tail KL by 46.2\% at the same 2,731\,KiB budget. At this budget ReCast-KV reaches .01241 mean TV. Dual 4 reaches .00718 with 2.5 times the storage (6,825\,KiB) (Appendix~\ref{app:transfer}).

\para{Selective state-space models}
Falcon-H1-1.5B~\cite{h1} runs a selective state-space model in parallel with attention. Across 216 prefixes of 512, 1,536 and 3,072 tokens, ReCast-KV reduces mean TV relative to ReCast-3 by 15.3\% at 1,024 cuts on fixed grids. With sparse protection on both readers, the advantage grows to 19.4\%.

\clearpage\section{End-to-End Storage and Serving Throughput}
\label{sec:serving}
\para{Shared reasoning trees}
On PRM800K~\cite{prm}, ReCast-3 cuts total persistent cache storage by \textbf{40.5\%} with BF16 attention and \textbf{47.1\%} with four-bit attention when retaining all 15,776 step boundaries. Retaining only the 1,798 forks saves 25.6\% and 39.9\%, respectively. These comparisons use sparse-only ReCast-3 at 1.25\,MiB versus Dual 4 at 2.50\,MiB and include attention pages, token IDs and shared parameters (Appendix~\ref{app:capacity}).

In the full tree, branches share attention pages, leaving just 49.92 attention positions per cut on average. Each cut still needs a recurrent checkpoint. With BF16 attention, replacing Dual 4 with ReCast-3 shrinks the pool from 47.52 to 28.27\,GiB while reducing mean TV from .01568 to .01460 on the sampled steps. Independent long prefixes devote more space to attention, reducing the fraction saved.

\subsection{Throughput with a Fixed Cache Budget}
We serve requests from a bank of 1,024 HellaSwag splits~\cite{hella} in bursts of eight. Each request scores four continuations together. On a hit, the worker copies the prefix cache and checkpoint from pinned host memory to the GPU. On a miss, it recomputes the prefix. We measure from burst release to the return of scores to the host, including queueing and transfers (Appendix~\ref{app:time}).

\begin{center}
\captionof{table}{\textbf{Scoring from a prebuilt cache.} Both ReCast readers use the full 1.50\,MiB codec and Dual 4 uses 2.50\,MiB. The logical capacity limits accessible entries. Rate counts requests per second over 512 jobs at 2.5\,GiB and 1,024 at 3.5\,GiB. Agreement compares the winning candidate with recomputation.}
\label{tab:queue}
\small
\begin{tabular*}{.99\linewidth}{@{\extracolsep{\fill}}rlrrrrr@{}}
\toprule
GiB & Reader & Entries & Hit (\%) & Rate & p95 (ms) & Agreement (\%)\\
\midrule
\rows queuerows.tex
\bottomrule
\end{tabular*}
\end{center}

At 2.5\,GiB, ReCast-3 fits all 1,024 entries compared with 760 for Dual 4. Raising the hit rate from 73.2\% to 100\% increases throughput by 5.4\% $[3.8,7.0]$ and reduces p95 latency from 388 to 362\,ms. ReCast-KV fits the same entries and spends more time on recovery, serving 20.83 requests per second.

\section{Conclusion}
The three inputs needed to resume a short convolution also predict the most recent writes to a recurrent matrix. ReCast exploits that overlap by learning which measurements best correct the replay.

\para{Limitations}
We measure one recovery per trajectory. Repeated lossy recovery may accumulate error, and rare code prefixes with long hexadecimal strings can still produce large deviations (Appendix~\ref{app:code}). The queue uses 74-token prefixes and one worker, without dynamic admission, eviction or batching across requests. The queue excludes writes, which we time separately with an unfused implementation. At 3.5\,GiB all entries fit and the extra recovery work leaves ReCast-3 throughput 4.1\% $[3.5,4.6]$ below Dual 4.

\para{Deployment guidance}
Choose ReCast-KV when many checkpoints share the predictor and lower mean TV justifies a longer read. For capacity-constrained serving, we recommend ReCast-3. Its three-input forecast, adaptive head scales and sparse outlier protection preserve the model's distribution more closely than Dual 4 while fitting more branches in memory and serving more requests per second.

\clearpage\appendix
\section{Evaluation sets and interpretation}
\label{app:data}
\subsection{Held-out and retrospective evaluations}
The unit of analysis is a request with one cut. The four sets below have 1,888 distinct request IDs in total. The five-source set doubles as the common input to the 2B, 4B and 9B scale comparison. We keep it separate from the equally sized bilingual set throughout. The lower block identifies separate analyses. Some inputs recur across analyses and count only once toward the four-set summary.

\begin{center}
\captionof{table}{\textbf{Which evidence supports which claim?} The counts refer to inputs, not the number of copies stored for pricing. Source identifiers in the last column locate the released records.}
\small
\begin{tabular*}{.99\linewidth}{@{\extracolsep{\fill}}lrp{.49\linewidth}l@{}}
\toprule
Set & Size & Role & Records\\
\midrule
Held-out & 320 & Full policy and component comparison & H81, H88\\
Five-source & 640 & Forecast across model sizes, retrospective check & H53, H64, H67\\
Extension & 288 & Long-document transfer and failures & H66, H83\\
Bilingual & 640 & Sparse protection and retrospective checks & H72, H79, H88\\
\midrule
Line generation & 256 & Free-running behavior on code & H76, H86\\
9B code & 256 + 80 & Five-source subset and separate stress set & H77\\
Falcon & 216 & Recurrence and length transfer & H73\\
Reasoning trees & $192$ each & Fidelity under two retention policies & H74\\
Scoring queue & 1,024 & Unique contexts in the serving bank & H78, H85\\
\bottomrule
\end{tabular*}
\end{center}

\para{Held-out}
Code contributes 40 insertions from separate Real FIM Eval repositories~\cite{fim}, 28 LCC documents and 92 RepoBench-P documents. Text contributes 60 VCSum, 50 MultiFieldQA-en and 50 MultiNews documents~\cite{longbench}. The mixed comparison against Dual 4 was a secondary analysis. The primary contrast specified for these requests was ReCast-KV with scaling alone versus sparse protection alone at one MiB. The paired TV difference is $-.00189$ $[-.00277,-.00092]$. The combined policy versus scaling alone and the code tail comparison were also specified before scoring. The matched Direct comparison is an additional ablation.

\para{Five-source}
We use 128 requests each from HellaSwag validation, PRM800K phase two test~\cite{prm}, Real FIM Eval additions, LCC and GovReport. The last two have 3,072--6,144 token prefixes. Insertions retain up to 1,536 left and 768 right tokens and withhold the middle marker until recovery. The primary comparison on this set was the fixed-grid ReCast-KV versus ReCast-3 result at 1,024 cuts for 2B.

\para{Extension and bilingual}
The extension has 96 documents each from Qasper, MultiNews and RepoBench-P. The bilingual set uses 160 each from LCC, RepoBench-P, 2WikiMQA and DuReader. For the latter, the prespecified one-MiB sparse-only ReCast-KV minus ReCast-3 TV difference is $-.00207$ $[-.00253,-.00162]$. These documents also informed the scale control. We evaluate plain continuations from these sources rather than their benchmark task scores.

\para{Separation and uncertainty}
We exclude repeated final 64-token windows and use source identifiers and context openings to filter overlapping documents. The combined-policy records for the three retrospective sets are in H83--H84. Intervals use seed 7391 and paired, source-stratified request resampling. They describe individual contrasts, without a familywise correction. The release includes the two analysis plans and all measured requests, including failures.

\clearpage\section{Fitting the transform and sharing a predictor}
\label{app:fit}
\para{Calibration}
The regression uses 192 prefixes distributed evenly across HotpotQA~\cite{hotpot}, Instinct code dialogues~\cite{instinct}, GSM8K~\cite{gsm} and No Robots~\cite{norobots}. The state calibration set uses the first 160 of these plus 48 QuALITY passages~\cite{quality} and 48 short dialogues. The two fits intentionally share training examples. For regression we standardize channels and apply a ridge penalty of .01 on up to 1,024 trailing positions per prefix. Each 2B map takes 2,048 inputs to $3\cdot2{,}048$ outputs. We store 16 levels between each group's minimum and maximum, using a BF16 scale and offset per 64 input channels per output.

\para{Sensitivity}
At each prediction let $p$ be the original distribution and $r$ independent random signs. For $u=\sqrt p\odot r-p\sum_j\sqrt{p_j}r_j$, the covariance is $\operatorname{diag}(p)-pp^\top$. Backpropagate independent probes through the logits for 16 positions to obtain state gradient $D_h$ for each head. Average $D_hD_h^\top/\sum_\ell\|D_\ell\|_F^2$ over prefixes. This pools value channels, ignores cross-head terms and normalizes each request's influence. For basis construction we damp the state second moment and sensitivity by $10^{-4}$ and .002 times their respective mean diagonals.

\para{Grids and packed arrays}
At widths 1, 2, 4 and 8, steps $d_b$ are 1.596, .9957, .335 and .045. Given the normalized scalar $x$, reconstruct
\[
 Q_b(x)=d_b\left(\operatorname{clip}(\lfloor x/d_b\rfloor,-2^{b-1},2^{b-1}-1)+1/2\right).
\]
Each width class is packed in coordinate order, rounding the number of selected entries down to whole bytes. Protected positions index the concatenated readings. The three stored inputs use symmetric maximum-absolute scaling and integer range $[-127,127]$.

\subsection{The group decision at a fixed price}
Let $H$ and $K$ denote the ReCast-3 and ReCast-KV forecasts. For head $h$ and forecast $p\in\{H,K\}$, let $R_{hp}$ be its weighted loss before sending any measurements. With gains and costs from Section~\ref{sec:learn}, define
\[
 J_{hp}(\eta)=-R_{hp}+\sum_{j\in h}\max_b(g_{hpjb}-\eta c_b),\quad g_{hpj0}=c_0=0 .
\]
\textbf{Proposition.} For disjoint predictor groups with fixed charge $f_g$ bits, an optimal penalized allocation opens group $g$ precisely when
\[
 \sum_{h\in g}[J_{hK}(\eta)-J_{hH}(\eta)]_+>\eta f_g/N ,
\]
breaking ties in favor of a closed group.

\textit{Proof.} With the prior fixed, every coordinate maximizes its own summand. A closed group earns $\sum_{h\in g}J_{hH}$. An open group pays its charge once and takes the larger score for each head. The difference gives the criterion. Costs are disjoint across groups. \hfill$\square$

Let $D$ denote empirical loss, $C$ charged bits and $A_0$ available bits after always-present costs. At any price $\eta\ge0$, $\min[D+\eta(C-A_0)]$ lower bounds the feasible minimum. We bisect the price, freeze the selected heads and reallocate widths. For five fixed-grid 2B allocations the gap relative to achieved table loss is at most .00066\%. This certificate concerns the training table with unrounded slopes. It gives no bound on output TV or KL.

\clearpage\section{Saturation and alternative quantizers}
\label{app:controls}
\subsection{Localizing quantization error}
For a mid-rise grid, the largest positive level is $c_b=(2^{b-1}-1/2)d_b$. At four bits this is 2.5125. On the 96 RepoBench-P requests in the extension set, five requests account for 83.4\% of fixed-grid ReCast-KV's total KL. On these five requests the largest standardized magnitudes at four bits range from 134 to 264. Even a modest raw state value can be exceptional relative to its fitted scale.

To localize the error, select the eight largest-KL requests per source for fixed-grid ReCast-KV. Hold the forecast and coordinate selection fixed. Supply either the true convolution buffer or the true prequantization readings for selected coordinates. The latter operation replaces measurements before applying Eq.~\eqref{eq:recovery}. The diagnostic has access to the exact state and ignores the cost of the substitutions.

\begin{center}
\captionof{table}{\textbf{Measurement substitutions on high-error requests. Mean KL in nats.} The last three columns replace the largest standardized readings or all readings. Even the final column leaves unmeasured directions to the forecast.}
\small
\begin{tabular*}{.98\linewidth}{@{\extracolsep{\fill}}lrrrrrr@{}}
\toprule
Source & MiB & Fixed grid & True buffer & 128 & 2,048 & All\\
\midrule
RepoBench-P & 1.5 & .46175 & .46435 & .02020 & .01147 & .01067\\
Code insertion & 1.0 & .03200 & .03001 & .02708 & .01971 & .00857\\
LCC & 1.0 & .08651 & .08484 & .07980 & .06873 & .06059\\
MultiNews & 1.5 & .52124 & .41946 & .49020 & .53822 & .33676\\
\bottomrule
\end{tabular*}
\end{center}

\para{The deployed reserve}
Sparse-only protects 2,048 coordinates ranked by $|u_j|$, at six bytes each. Scale-only reserves 768 bytes and uses 576. The full policy in Section~\ref{sec:codec} pays for 1,952 readings and 288 scales. Each allocation is recomputed after deducting the reserve. On the bilingual set, protecting 2,048 readings reduces one-MiB ReCast-KV tail KL from .3077 to .1120 on 320 code requests. The change is $-.1957$ $[-.3714,-.0573]$. On the held-out set, adding sparse protection to scaling reduces one-MiB ReCast-KV tail KL from .0655 to .0265, a change of $-.0390$ $[-.0931,-.0052]$. The latter tail contains just eight requests.

\subsection{Spatial controls}
For Dual 4 we use FP16 row and column scales and signed levels from $-7$ to $7$. We estimate diagonal readout weights on 32 calibration prefixes. At write time, we fix row scales and alternate rounding with weighted least-squares updates of the column scales for five iterations. The implementation is an adaptation of the two-axis approach in STEPQuant~\cite{step} to a resting state.

As additional controls we apply scalar quantization to native axes or one signed Hadamard rotation, following the general approach of EDEN and TurboQuant~\cite{eden,tq}. Each 128-element vector uses its own BF16 RMS and a Lloyd--Max codebook fitted to a standard normal. We use 500 updates of the conditional means, without an additional residual code or debiasing.

\begin{center}
\captionof{table}{\textbf{Rotation controls on the bilingual set.} Packed KiB per cut at 1,024 cuts and mean TV multiplied by 1,000. Three-bit codes pack eight readings into three bytes.}
\small
\begin{tabular*}{.95\linewidth}{@{\extracolsep{\fill}}lrrrrrr@{}}
\toprule
&\multicolumn{2}{c}{2 bits}&\multicolumn{2}{c}{3 bits}&\multicolumn{2}{c}{4 bits}\\
\cmidrule(lr){2-3}\cmidrule(lr){4-5}\cmidrule(lr){6-7}
Basis & KiB & TV & KiB & TV & KiB & TV\\
\midrule
\rows rotated.tex
\bottomrule
\end{tabular*}
\end{center}

\clearpage\section{Retrospective results and code diagnostics}
\label{app:code}
\begin{center}
\captionof{table}{\textbf{The three retrospective sets.} ReCast-3 and ReCast-KV use the full 1.50\,MiB codec. Dual 4 uses 2.50\,MiB. TV and KL are multiplied by 1,000. Agreement and accuracy are percentages. The last two columns report code-only worst 5\% KL in nats and maximum TV in original units.}
\small
\begin{tabular*}{.99\linewidth}{@{\extracolsep{\fill}}llrrrrrr@{}}
\toprule
Set & Reader & TV & KL & Agree & Acc. & Tail & Max TV\\
\midrule
\rows retro.tex
\bottomrule
\end{tabular*}
\end{center}
ReCast-3 improves TV over Dual 4 on 567 of 640 five-source requests, 243 of 288 extension requests and 530 of 640 bilingual requests. On the bilingual set, giving Direct the same adaptive treatment yields TV .01602. The three-step forecast lowers this to .01500, a difference of $-.00102$ $[-.00134,-.00070]$. 

\para{Tail behavior}
ReCast-3 has higher code tail KL than Dual 4 on three of the four sets in Figure~\ref{fig:effects}. All four paired intervals include zero. On a 3,599-token LCC prefix ending in a long hexadecimal string, TV reaches .356 for ReCast-3, .306 for ReCast-KV and .049 for Dual 4.

\para{Changing the end of a code prefix}
In 48 other LCC documents we keep the first 1,856 tokens and append 192 tokens of original text, random uppercase hex, the same stream separated by quotes and commas every eight characters, or random lowercase letters. Each condition supplies its own continuation. We exclude these synthetic requests from the natural data sets.

\begin{center}
\captionof{table}{\textbf{Matched substitutions.} Mean and maximum TV multiplied by 1,000 over 48 documents per condition. Learned readers use the full policy at 1.50\,MiB.}
\small
\begin{tabular*}{.98\linewidth}{@{\extracolsep{\fill}}lrrrrrrrr@{}}
\toprule
&\multicolumn{2}{c}{Original text}&\multicolumn{2}{c}{Hex}&\multicolumn{2}{c}{Grouped hex}&\multicolumn{2}{c}{Letters}\\
\cmidrule(lr){2-3}\cmidrule(lr){4-5}\cmidrule(lr){6-7}\cmidrule(lr){8-9}
Reader & Mean & Max. & Mean & Max. & Mean & Max. & Mean & Max.\\
\midrule
\rows strings.tex
\bottomrule
\end{tabular*}
\end{center}

Removing separators raises mean TV for ReCast-KV by .00710 $[.00593,.00833]$, resampling documents. Each learned reader deteriorates on 47 of 48 prefixes, and Dual 4 on 44. Random letters also raise error. These substitutions change the number of characters per token and the continuation itself, limiting any interpretation specific to punctuation.

\para{Free generation and sensitivity to batch shape}
We draw 128 LCC and 128 RepoBench-P prompts using the public \href{https://github.com/THUDM/LongBench/blob/main/LongBench/config/dataset2prompt.json}{LongBench prompt}. We remove repeated starts and previously used document IDs and retain up to 2,048 tokens at each end. We hold back the final token until recovery. The \href{https://github.com/THUDM/LongBench/blob/main/LongBench/metrics.py}{line filter} skips lines containing a backtick, hash or two adjacent slashes. Dataset matching ignores surrounding whitespace.

Changing the generation batch from eight readers to four changes 11 of the 256 uncompressed lines. Holding the eight-reader uncompressed reference fixed gives 227 matches for full ReCast-KV and 211 for Dual 4, a difference of 6.25 points $[1.17,11.33]$. The main comparison uses a common batch of four.

\clearpage\section{Transfer to a larger model and a different recurrence}
\label{app:transfer}
\para{Qwen3.5-9B}
The regression bank uses 226,820,096 bytes and each history 304,128 bytes. One T4 streams feed-forward blocks with a host-backed embedding. We move output weights to GPU after 20 requests, retaining FP16 prefix and FP32 continuation projections. Each batch includes a dense reference. We exclude offloading from all timing claims.

\begin{center}
\captionof{table}{\textbf{9B code at 1,024 cuts.} Each learned reader uses 2,731\,KiB, Dual 4 uses 6,825.4\,KiB. TV is multiplied by 1,000. Mean, worst 5\% and maximum KL are in nats. Tail sizes are 13 and 4 requests. The sets are disjoint.}
\small
\renewcommand{\arraystretch}{1.05}
\setlength{\tabcolsep}{3.2pt}
\begin{tabular*}{.99\linewidth}{@{\extracolsep{\fill}}lrrrrrrrr@{}}
\toprule
&\multicolumn{4}{c}{Insertion and LCC (256)}&\multicolumn{4}{c}{Separate code set (80)}\\
\cmidrule(lr){2-5}\cmidrule(lr){6-9}
Reader & TV & KL & Tail & Max. & TV & KL & Tail & Max.\\
\midrule
\rows nine.tex
\bottomrule
\end{tabular*}
\end{center}

The sparse policy stores 5,461 FP16 readings and their 32-bit positions. The full policy pays for 768 head scales and 5,205 readings. On 256 requests, the ReCast-KV tail change from fixed to full is $-.0160$ $[-.0217,-.0106]$. The 80 requests comprise the code subset of a separate 400-request suite. The same items gave .622 mean KL for ReCast-KV under a different payload budget with 16-bit regression and four-bit history. At matched cost, sparse protection alone raises the ReCast-KV tail estimate on these 80 requests. The full ReCast-KV change from fixed is $-.376$ $[-1.092,.135]$. For ReCast-3, scaling alone reduces mean KL by .144 $[.047,.258]$ but leaves one request at 3.10 nats.

\para{Falcon-H1-1.5B}
Training uses retokenized prefixes with up to 512 calibration tokens. The model has 24 parallel layers with 48 heads each and a $256\times64$ state per head. We predict 2,048 inputs at a layer from 1,536 features in three nearby attention layers. We replay selective updates and group by layer at 4,096\,KiB per cut.

\begin{center}
\captionof{table}{\textbf{Falcon transfer by prefix length.} Each length includes 24 requests each from LCC, GovReport and Qasper. TV and KL are multiplied by 1,000. Sparse rows reserve 8,192 readings.}
\small
\renewcommand{\arraystretch}{1.05}
\begin{tabular*}{.97\linewidth}{@{\extracolsep{\fill}}lrrrrrr@{}}
\toprule
Reader & Cuts & TV 512 & TV 1,536 & TV 3,072 & All TV & All KL\\
\midrule
\rows falcon.tex
\bottomrule
\end{tabular*}
\end{center}

The selector opens 17 layers at 256 cuts and all 24 at 1,024. At the latter size its TV exceeds fixed ReCast-KV by .00038 $[.00017,.00059]$. Calibration states reach 66,358 in magnitude. We retain them in FP32, center before accumulating covariance and factor in FP64. Uncompressed recovery differs from an uncut call by at most $1.32\times10^{-6}$ mean TV on six calibration prefixes.

\clearpage\section{Sensitivity of the attention forecast}
\label{app:precision}
We vary the precision and order of the attention features, the regression training data and the continuation length. These diagnostics use the controlled one-MiB fixed-grid setting in Table~\ref{tab:scale} at 2B and 1,024 cuts. They isolate the attention forecast from the adaptive measurement policy.

\subsection{Forecasting with quantized attention}
Quantize rotated keys and values in groups of 64 channels using signed integers and one BF16 scale per group. Only the stored representation changes. Compare the output to two references. The first restores the exact recurrent state with the same quantized attention cache. The second keeps both memories uncompressed. The former isolates recovery error, while the latter measures the combined change in the model's output.

\para{Isolating a feature mismatch}
On 160 diagnostic requests ReCast-KV improves mean TV over ReCast-3 by 9.8\% with eight-bit attention and worsens it by 17.4\% with four-bit attention, measured against the first reference. At four bits, giving only the predictor access to the original features reduces its TV from .03100 to .02376. Reversing the feature order instead gives .03354. Both interventions leave the attention computation itself on the same correctly ordered quantized cache. A separate control replaces attention features with token embeddings with the same prediction shape, weight precision and replay length. Across the 640 five-source requests with BF16 attention its TV is .02682, compared with .02445 for ReCast-KV.

\para{Matching the training distribution}
We fit the regressor on keys and values quantized and reconstructed before undoing the rotary transform. We compare replacing just this map to refitting both the regression and the state code. The comparison uses the remaining 480 requests, previously evaluated with BF16 attention. The intervention was fixed before their four-bit evaluation.

\begin{center}
\captionof{table}{\textbf{Four-bit attention on 480 requests.} TV and KL multiplied by 1,000. Replacing the regression alone preserves the previously written recurrent packets.}
\small
\begin{tabular*}{.96\linewidth}{@{\extracolsep{\fill}}lrrrr@{}}
\toprule
&\multicolumn{2}{c}{Same attention}&\multicolumn{2}{c}{Uncompressed}\\
\cmidrule(lr){2-3}\cmidrule(lr){4-5}
Recurrent reader & TV & KL & TV & KL\\
\midrule
\rows kvquant.tex
\bottomrule
\end{tabular*}
\end{center}

Replacing the predictor alone gives a paired TV change relative to ReCast-3 of $-.00158$ $[-.00214,-.00111]$ against the same-attention reference. The difference between full retraining and changing only the regression is $.00011$ $[-.00018,.00042]$.

\subsection{Sensitivity to fitting and continuation length}
We redraw the training records, probe signs and positions within books, and refit the complete reader. For seeds 301, 941 and 1541 on the same 160 five-source requests, ReCast-KV improves TV over ReCast-3 by 9.9\%, 7.8\% and 6.5\%, respectively. The 95\% intervals for all three differences exclude zero. The group rule of Appendix~\ref{app:fit} opens zero groups at 256 cuts, five at 512, and all six at 1,024. Of 288 heads, 35 still use ReCast-3 in the largest pool.

We also resume the first 64 LCC and 64 GovReport prefixes once and score 128 positions under a common continuation. The average ReCast-KV minus ReCast-3 TV difference is $-.00101$ $[-.00135,-.00070]$. On the final 16 positions both readers agree with the uncompressed model's top token 98.34\% of the time.

\clearpage\section{Persistent storage with shared prefixes}
\label{app:capacity}
For $L$ allocated attention positions and $N$ cuts, persistent storage is $M=L(c_{\rm KV}+4)+NB_{\mathrm{cut}}$, including four bytes per token ID. At 2B, $c_{\rm KV}=6\cdot2\cdot2\cdot256\cdot2=12{,}288$ bytes in BF16 or 3,264 bytes at four bits with a BF16 scale per 64 entries. With 2,029 positions per independent prefix and BF16 attention, moving from 2.50\,MiB Dual 4 to 1.50\,MiB ReCast-3 saves 3.8\% of the pool.

\subsection{A reasoning tree with two retention policies}
We build a trie of PRM800K phase two test trajectories~\cite{prm}. Exact duplicate prefixes share a checkpoint. One policy retains every annotated step boundary after at least 68 prefix tokens. The other retains only forks with multiple distinct completions. Counting unique attention positions on the root-to-cut paths with 16-token pages gives 787,552 positions for 15,776 steps and 363,776 positions for 1,798 forks. This amounts to 49.92 and 202.32 attention positions per cut.

We refit the allocation at each pool size. These measurements use sparse protection alone. For four-bit attention ReCast-KV uses the adapted regression from Appendix~\ref{app:precision}. We sample one eligible step from each of 192 questions per policy, excluding the questions in the five-source set. The two samples may overlap. We take the first candidate with 16 tokens, regardless of its rating. Fidelity averages over sampled questions. Storage includes the entire retained trie.

\begin{center}
\captionof{table}{\textbf{Total resident GiB and incremental TV on branching inputs.} Parentheses give recurrent KiB per cut. TV is multiplied by 1,000 and measured relative to exact recurrence at the same attention precision.}
\small
\begin{tabular*}{.98\linewidth}{@{\extracolsep{\fill}}llrrrr@{}}
\toprule
& &\multicolumn{2}{c}{BF16 attention}&\multicolumn{2}{c}{Four-bit attention}\\
\cmidrule(lr){3-4}\cmidrule(lr){5-6}
Policy & Reader & GiB & TV & GiB & TV\\
\midrule
\rows trie.tex
\bottomrule
\end{tabular*}
\end{center}

Relative to Dual 4, ReCast-3 at 1,280\,KiB saves 40.5\% of total storage with BF16 attention and 47.1\% with four-bit attention when every step is kept. At forks the savings fall to 25.6\% and 39.9\%. Against the fully uncompressed model at four-bit forks, ReCast-3 and Dual 4 give TV .02661 and .02668. Moving from 1,088\,KiB ReCast-3 to 1,024\,KiB ReCast-KV saves 3.8\% or 5.1\% of the all-step pools.

\subsection{Offline replay of the FreeInference trace}
The FreeInference trace~\cite{trace} supplies 327,548 requests with prompt block identities. We consider only completed requests for reuse. Separate LRU rankings govern 16-token attention blocks and recurrent checkpoints. At completion we admit the terminal full block and a previously matched branch position, if present. A cut is usable when its checkpoint and the full attention prefix both survive.

After subtracting shared tensors we choose among 14 memory splits by mean remaining prefill tokens on day one. For the other 311,786 requests at 16\,GiB with BF16 attention, the fixed-grid one-MiB ReCast-3 and ReCast-KV readers leave 2,605 and 2,612 prefill tokens per request. Dual 4 leaves 2,668. ReCast-KV skips cuts shorter than 68 tokens. The trace provides block identities for offline reuse analysis and lacks the tokens needed to measure fidelity.

\clearpage\section{Timing protocol and scoring queue}
\label{app:time}
\subsection{A single checkpoint on the GPU}
We use four code prefixes and 30 interleaved repetitions per prefix on an RTX 4060 Laptop GPU. CUDA graphs are captured before measurement and timed after warm-up. Write starts with the recurrent matrix and recent layer inputs available. Read reconstructs the matrices and convolution buffers. Hit includes recovery, the uncached suffix and prediction of the next token. All data for this experiment are resident on the GPU.

\begin{center}
\captionof{table}{\textbf{Device-resident costs in milliseconds.} Each column summarizes 120 measurements. Write and read use the 16-token timing series. Learned readers have a one-MiB cap, while Dual 4 occupies 2.50\,MiB. These timings are separate from the queue's 1.50\,MiB learned readers.}
\small
\begin{tabular*}{.99\linewidth}{@{\extracolsep{\fill}}lrrrrr@{}}
\toprule
Reader & Write & Read & Hit 16 & Hit 16 p95 & Hit 128\\
\midrule
\rows timings.tex
\bottomrule
\end{tabular*}
\end{center}

The full writer runs two head reductions, global top-$k$ selection and packing as separate operations. On the one-MiB readers, ReCast-3 and ReCast-KV take 3.95 and 6.18\,ms to restore device-resident state. Dual 4 takes 2.51\,ms. Writes take 5.65, 4.73 and 7.22\,ms, respectively. The full ReCast-3 and scale-only readers have nearly identical median recovery times. Relative to ReCast-3, the full ReCast-KV reader adds 2.30\,ms to a 16-token hit. The end-to-end benefit also depends on the number of times a checkpoint is read before eviction.

\subsection{A fixed bank of scoring requests}
We select 1,024 HellaSwag validation contexts with unique first 74 tokens. Thirty-five also appear in the five-source set. After each cached prefix we process the remaining 0--16 context tokens, a common token and the first 15 tokens of each candidate. Four continuations share one GPU batch padded to 32 positions. Scores average the log probabilities of the first 16 tokens per candidate, ignoring padding.

\para{Capacity and transfers}
The host holds all policies in pinned memory to permit interleaving. Each entry contains prefix IDs, the attention cache and the recurrent packet with tensor segments aligned to 16 bytes. We permute the bank once. Given limit $M$, shared charge $F$ and aligned entry bill $b$, the worker can reach the first $\min(1{,}024,\lfloor(M-F)/b\rfloor)$ entries. A miss forces an actual prefill with no admission. The logical limit changes the accessible entries without generating physical memory pressure.

\para{Queueing and uncertainty}
Each burst releases eight jobs simultaneously. Timing includes earlier jobs in the burst, copies to the GPU, computation and return of the scores. We reshuffle policy order at every burst. The 2.5\,GiB comparison uses the same 512 jobs for all policies. The 3.5\,GiB comparison covers all 1,024. We divide completed jobs by summed burst durations and resample matched bursts 10,000 times for relative throughput intervals. Recomputing every prefix achieves 16.47 requests per second.

A separate run with sparse protection alone gives relative ReCast-3 gains of 6.9\% at 2.5\,GiB and $-3.1\%$ at 3.5\,GiB. The two runs execute 19,456 requests in total including recomputation controls and other capacity settings. The input bank is shared across runs. These are repeated service measurements on 1,024 contexts.

\end{document}